%% file: neurips_2025.tex
\documentclass{article}

\usepackage[dblblindworkshop, final]{neurips_2025}
\usepackage{times}
\usepackage{latexsym}
\usepackage{array}
\usepackage{booktabs}
\usepackage{geometry}
\usepackage{rotating}   
\usepackage{booktabs}
\usepackage{tabularx}   
\usepackage{ragged2e}   
\usepackage{array}
\usepackage{tabularx,booktabs,makecell}
\usepackage{caption}
\usepackage{booktabs}
\usepackage{adjustbox}
\usepackage{float}
\usepackage{tabularx}
\usepackage{booktabs}
\usepackage{adjustbox}
\usepackage{float}
\usepackage{caption}
\usepackage{tabularx}
\usepackage{adjustbox} 
\usepackage[T1]{fontenc}
\usepackage[utf8]{inputenc}
\usepackage{booktabs}
\usepackage{array}
\usepackage{rotating}   
\usepackage{booktabs}
\usepackage{array}
\usepackage{caption}
\usepackage{adjustbox}
\usepackage{pdflscape}
\usepackage{caption}
\usepackage[T1]{fontenc}

\usepackage[utf8]{inputenc}

\usepackage{microtype}

\usepackage{inconsolata}

\usepackage{graphicx}
\usepackage{tcolorbox}
\usepackage{amsmath}

\usepackage[utf8]{inputenc} 
\usepackage[T1]{fontenc}    
\usepackage[hyperfootnotes=false]{hyperref}       
\usepackage{url}            
\usepackage{booktabs}       
\usepackage{amsfonts}       
\usepackage{nicefrac}       
\usepackage{microtype}      
\usepackage{xcolor}         
\usepackage{tabularx}
\usepackage{booktabs}
\usepackage{siunitx}
\usepackage{booktabs,tabularx,siunitx,makecell}
\title{From Scenes to Semantics: PersianClevr for Bilingual 3D Visual Reasoning}

\workshoptitle{VLM4RWD}

\makeatletter
\renewcommand{\@trackname}{Presented as a Spotlight at the
VLM4RWD Workshop, 39th Conference on Neural Information
Processing Systems (NeurIPS 2025).}
\makeatother

\author{%
  Kianoosh Vadaei\thanks{Equal first authors.} \\
  Department of Computer Engineering \\
  University of Isfahan \\
  Isfahan, Iran \\
  \texttt{k.vadaei@mehr.ui.ac.ir} \\
  \And
  Melika Shirian\footnotemark[1] \\
  Department of Computer Engineering \\
  University of Isfahan\\
  Isfahan, Iran \\
  \texttt{melika.shi@mehr.ui.ac.ir} \\
  \And
  Arshia Hemmat\footnotemark[1] \\
  Department of Computer Science \\
  University of Oxford\\
  Oxford, UK \\
  \texttt{amirarshia.hemmat@kellogg.ox.ac.uk} \\
  \And
  Mohammad Hassan Heydari\thanks{Equal second authors.} \\
  Department of Computer Engineering \\
  University of Isfahan \\
  Isfahan, Iran \\
  \texttt{m.heydari@mehr.ui.ac.ir} \\
  \And
  Ali Mamanpoosh\footnotemark[2] \\
  Department of Computer Engineering \\
  University of Isfahan \\
  Isfahan, Iran \\
  \texttt{ali.mnp.uni@mehr.ui.ac.ir} \\
  \And
  Afsaneh Fatemi \\
  Department of Computer Engineering \\
  University of Isfahan \\
  Isfahan, Iran \\
  \texttt{a\_fatemi@eng.ui.ac.ir}
}

\hypersetup{
  pdftitle={From Scenes to Semantics: PersianClevr for Bilingual 3D Visual Reasoning},
  pdfauthor={Kianoosh Vadaei, Melika Shirian, Arshia Hemmat, Mohammad Hassan Heydari, Ali Mamanpoosh, Afsaneh Fatemi}
}

\begin{document}

\maketitle

\begin{abstract}
    Vision–language models (VLMs) have made rapid progress on 2D visual reasoning, yet robust three-dimensional (3D) understanding and multilingual generalisation (particularly in Persian) remain underexplored. To address this gap, we introduce PersianClevr, a bilingual (English–Persian) benchmark targeting 3D scene understanding across five reasoning skills: attribute identification, counting, comparison, spatial relationships, and logical operations. PersianClevr is constructed by unifying CLEVR, Super-CLEVR, and ClevrTex; we synthesize missing question–answer pairs for ClevrTex with an instruction-tuned vision LLM and categorise items using an automated pipeline, then translate and balance the full set to yield parallel English–Persian splits. We outline evaluation protocols that test instructed VLMs in zero-shot and in-context learning settings, and include standard text metrics (BLEU, METEOR, ROUGE) for assessing translation quality alongside task accuracy. Together, these components provide a controlled, multilingual testbed for diagnosing compositional and spatial reasoning in 3D. We present baseline experiments and analyses to chart current strengths and failure modes, explicitly positioning PersianClevr as an evaluation resource for 3D-aware, multilingual VLMs rather than a new modeling technique.\footnote{dataset: \url{https://huggingface.co/datasets/PrismaticLab/PersianClevr}}
\end{abstract}

\section{Introduction}
\label{sec:intro}
\input{sections/Introduction}

\section{Background and Related Works}
\label{sec:related_work}
\input{sections/background_and_related_work}

\section{Dataset}
\label{sec:dataset}
\input{sections/dataset}

\section{Zero- and Few-Shot 3D Reasoning with Instructed VLMs}
\label{sec:experiments}

\input{sections/experiments}

\section{Findings and Analysis on VLMs’ 3D Visual Understanding}
\label{sec:discussion}
\input{sections/discussion}

\newpage
\bibliographystyle{plainnat}
\bibliography{custom}


\appendix

\section{Dataset Documentation and Additional Information}
\label{app:data}
\input{appendix/dataset}

\clearpage
\section{Evaluations}
\label{app:evaluation}
\input{appendix/evaluation}

\section{ Prompts}
\label{app:prompts}
\input{appendix/prompts}

\section{Computational Resources and Access}
\label{app:compute}
\input{appendix/resources}

\section{Limitation}
\label{app:limitation}
\input{appendix/limitations}

\newpage
\section*{NeurIPS Paper Checklist}


\begin{enumerate}

\item {\bf Claims}
    \item[] Question: Do the main claims made in the abstract and introduction accurately reflect the paper's contributions and scope?
    \item[] Answer: \answerYes{}
    \item[] Justification: The abstract and introduction clearly state the paper’s main contributions—introducing PersianClevr as a bilingual benchmark for 3D visual reasoning, describing its construction pipeline, and defining five reasoning categories.

\item {\bf Limitations}
    \item[] Question: Does the paper discuss the limitations of the work performed by the authors?
    \item[] Answer: \answerYes{}
    \item[] Justification: The Appendix (Limitation section) outlines key limitations, including reliance on synthetic scenes, limited dataset scale, and restricted reasoning and object diversity.

\item {\bf Theory assumptions and proofs}
    \item[] Question: For each theoretical result, does the paper provide the full set of assumptions and a complete (and correct) proof?
    \item[] Answer: \answerNA{}.
    \item[] Justification: The paper contains no theoretical results or proofs; Sections 3–6 focus solely on empirical methods and evaluations, instead, it focuses on dataset construction, evaluation protocols, and empirical findings.

    \item {\bf Experimental result reproducibility}
    \item[] Question: Does the paper fully disclose all the information needed to reproduce the main experimental results of the paper to the extent that it affects the main claims and/or conclusions of the paper (regardless of whether the code and data are provided or not)?
    \item[] Answer: \answerYes{}
    \item[] Justification: Sections 3.1 and 3.3, along with the Appendix, include detailed descriptions of dataset construction, evaluation setup, and all prompt templates, providing enough information for others to reproduce the benchmark and main experimental results.

\item {\bf Open access to data and code}
    \item[] Question: Does the paper provide open access to the data and code, with sufficient instructions to faithfully reproduce the main experimental results, as described in supplemental material?
    \item[] Answer: \answerYes{}
    \item[] Justification: Section 3.1 and the Appendix describe that the PersianClevr dataset and scripts will be released with instructions to reproduce the benchmark and experiments.

\item {\bf Experimental setting/details}
    \item[] Question: Does the paper specify all the training and test details (e.g., data splits, hyperparameters, how they were chosen, type of optimizer, etc.) necessary to understand the results?
    \item[] Answer: \answerYes{}
    \item[] Justification: Sections 3.3 and 4.1–4.5 clearly specify dataset splits, evaluation settings, prompting strategies, and model usage, providing sufficient detail to understand the experimental setup.

\item {\bf Experiment statistical significance}
    \item[] Question: Does the paper report error bars suitably and correctly defined or other appropriate information about the statistical significance of the experiments?
    \item[] Answer: \answerNo{}
    \item[] Justification:
    This work is primarily a dataset/benchmark release. The tables include single-pass, deterministic baseline runs (fixed prompts, temperature{=}0, fixed decoding) provided only as reference points rather than hypothesis tests.

\item {\bf Experiments compute resources}
    \item[] Question: For each experiment, does the paper provide sufficient information on the computer resources (type of compute workers, memory, time of execution) needed to reproduce the experiments?
    \item[] Answer: \answerYes{}
    \item[] Justification: Appendix A.8 specifies GPU type, memory, cloud provider, and total compute time used, providing sufficient reproducibility details.
    
\item {\bf Code of ethics}
    \item[] Question: Does the research conducted in the paper conform, in every respect, with the NeurIPS Code of Ethics \url{https://neurips.cc/public/EthicsGuidelines}?
    \item[] Answer: \answerYes{}
    \item[] Justification: The work follows the NeurIPS Code of Ethics, using only synthetic and publicly available data with no human subjects, privacy risks, or potential for harmful use.

\item {\bf Broader impacts}
    \item[] Question: Does the paper discuss both potential positive societal impacts and negative societal impacts of the work performed?
    \item[] Answer: \answerNA{}.
    \item[] Justification: The work introduces a synthetic benchmark, which has no direct societal impact beyond methodological research.
    
\item {\bf Safeguards}
    \item[] Question: Does the paper describe safeguards that have been put in place for responsible release of data or models that have a high risk for misuse (e.g., pretrained language models, image generators, or scraped datasets)?
    \item[] Answer: \answerNA{}.
    \item[] Justification: The paper poses no misuse risks, as it releases only synthetic benchmark data without real images, human content, or pretrained models requiring safeguards.

\item {\bf Licenses for existing assets}
    \item[] Question: Are the creators or original owners of assets (e.g., code, data, models), used in the paper, properly credited and are the license and terms of use explicitly mentioned and properly respected?
    \item[] Answer: \answerYes{}
    \item[] Justification: The paper cites all major datasets used (CLEVR, Super-CLEVR, and ClevrTex) and provides proper credit. In Appendix (Dataset section), the authors explicitly mention that the datasets are used under the CC-BY 4.0 license, satisfying licensing and attribution requirements.

\item {\bf New assets}
    \item[] Question: Are new assets introduced in the paper well documented and is the documentation provided alongside the assets?
    \item[] Answer: \answerYes{}
    \item[] Justification: Section 3.1 (Dataset Construction) and the Appendix document the new dataset, detailing its composition, generation process, and intended use.
    \begin{itemize}
        \item The answer NA means that the paper does not release new assets.
        \item Researchers should communicate the details of the dataset/code/model as part of their submissions via structured templates. This includes details about training, license, limitations, etc. 
        \item The paper should discuss whether and how consent was obtained from people whose asset is used.
        \item At submission time, remember to anonymize your assets (if applicable). You can either create an anonymized URL or include an anonymized zip file.
    \end{itemize}

\item {\bf Crowdsourcing and research with human subjects}
    \item[] Question: For crowdsourcing experiments and research with human subjects, does the paper include the full text of instructions given to participants and screenshots, if applicable, as well as details about compensation (if any)? 
    \item[] Answer: \answerNA{}.
    \item[] Justification: The paper does not involve any crowdsourcing or research with human subjects; all data are synthetically generated and automatically processed.

\item {\bf Institutional review board (IRB) approvals or equivalent for research with human subjects}
    \item[] Question: Does the paper describe potential risks incurred by study participants, whether such risks were disclosed to the subjects, and whether Institutional Review Board (IRB) approvals (or an equivalent approval/review based on the requirements of your country or institution) were obtained?
    \item[] Answer: \answerNA{}.
    \item[] Justification: The research does not involve human subjects or participant studies, so no IRB or equivalent ethical review was required.

\item {\bf Declaration of LLM usage}
    \item[] Question: Does the paper describe the usage of LLMs if it is an important, original, or non-standard component of the core methods in this research? Note that if the LLM is used only for writing, editing, or formatting purposes and does not impact the core methodology, scientific rigorousness, or originality of the research, declaration is not required.
    \item[] Answer: \answerYes{}
    \item[] Justification: Sections 3.1 describe the use of LLMs for generating question–answer pairs, categorizing items, and translating text as core components of the dataset construction process.

\end{enumerate}

\end{document}

%% file: sections/Introduction.tex
Visual understanding in artificial intelligence (AI) has evolved rapidly, driven by advances in deep learning and multimodal architectures that integrate vision and language. As AI systems increasingly engage with complex visual tasks, vision-language models (VLMs) have emerged as pivotal frameworks, allowing machines to interpret and reason over both textual and visual inputs \cite{tg2024enhancingvisionmodelstextheavy}. Despite significant progress in object recognition, spatial reasoning, and scene understanding, these models still struggle with fundamental challenges related to three-dimensional (3D) perception and real-world scene complexity \cite{zhang2024insightsee}. The reliance on two-dimensional (2D) feature representations remains a bottleneck, as such representations fail to fully capture depth, occlusion, and intricate spatial relationships that define real-world environments \cite{wang2024haloquest}. While models have excelled in benchmark datasets for tasks such as visual question answering (VQA) and image captioning, their ability to generalize across diverse visual domains remains an open question \cite{ghosh2024exploring}. Furthermore, despite increasing interest in multilingual AI, the interaction between linguistic variation and visual reasoning remains insufficiently explored \cite{han2024multimodal}. These gaps highlight the need for systematic evaluation frameworks that account for both scene complexity and linguistic diversity, and our work contributes such a framework in the form of a benchmark rather than a new model, ultimately enabling a more holistic understanding of how AI models perceive and process the visual world\cite{kodali2022recent}.

\begin{figure}[htbp]
  \centering
  \includegraphics[width=\linewidth]{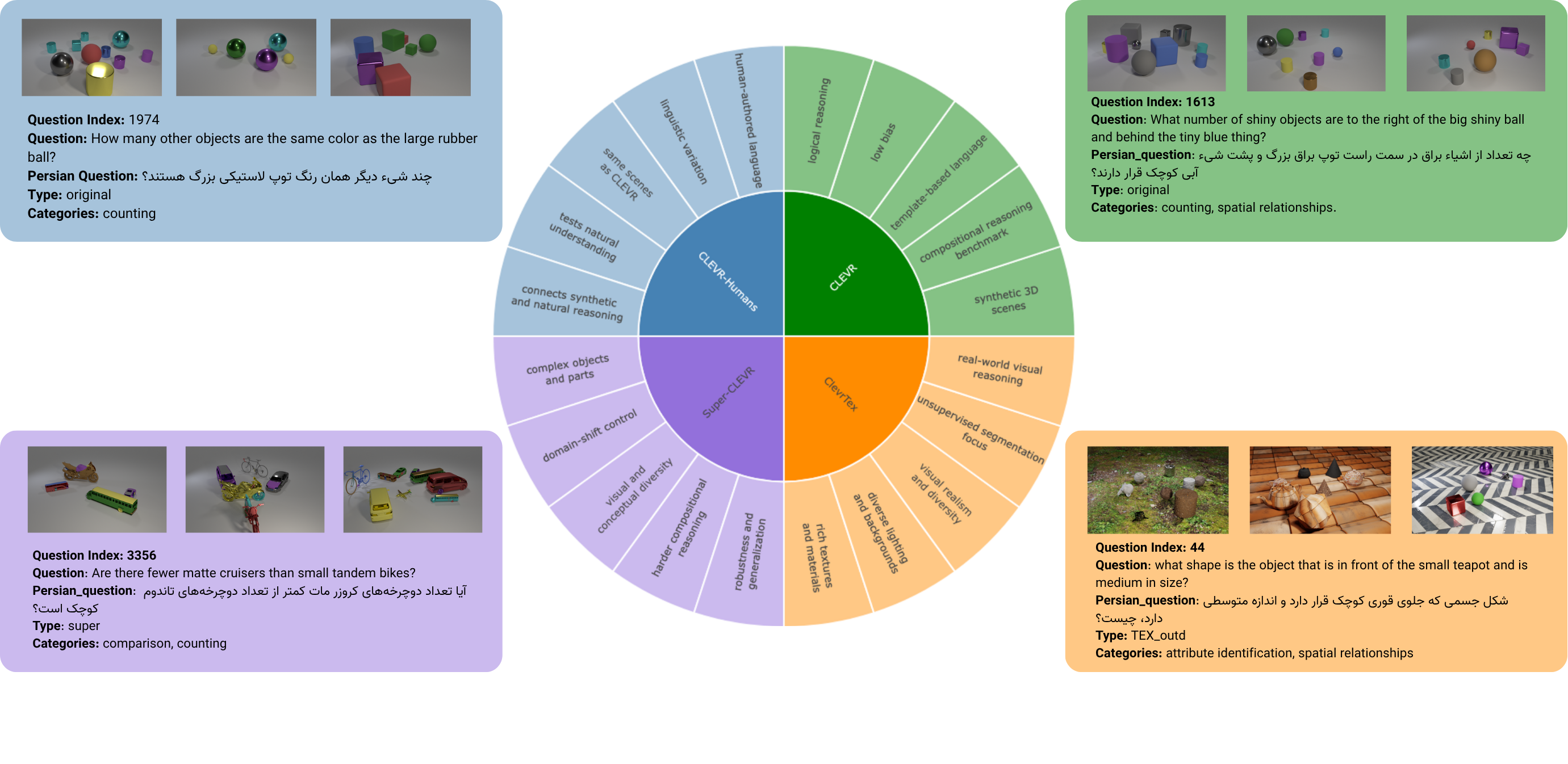}
  \caption{Overview figure illustrating example questions, categories, and the CLEVR family wheel.}
  \label{fig:dataset-overview}
\end{figure}

Building on this foundation, recent efforts in multilingual vision-language models have showcased notable progress in extending robust visual understanding to a wider range of languages and cultural contexts. Yet, the ability to handle three-dimensional scenes—where intricate depth cues, occlusions, and spatial relationships play a pivotal role—remains relatively unexplored, particularly for Persian. This gap is most apparent in tasks like visual question answering (VQA), where models must integrate linguistic comprehension with the complexities of 3D visual reasoning, including counting objects, assessing occlusions, and inferring detailed spatial arrangements \cite{delitzas2023multi, parelli2023clip, dwedari2023generating, yang20243d}. While proprietary or private models have demonstrated commendable performance on simpler Persian datasets, they have not been systematically tested on any comprehensive benchmark that targets 3D scene understanding. As a result, there is a pressing need for specialized evaluation frameworks that can rigorously assess how well different model architectures—and by extension, different linguistic capabilities—transfer to the nuanced challenges of 3D perception in Persian. Addressing this gap would not only advance the state of the art in multilingual AI but also foster a more inclusive global community equipped to tackle real-world visual tasks that transcend the limitations of traditional 2D benchmarks \cite{fu2024scene, li2023empirical, man2024situational}. An overview of the four constituent sources and example bilingual QA pairs is shown in Fig.~\ref{fig:dataset-overview}.

%% file: sections/background_and_related_work.tex
\subsection{3D Scene Representation and Illusion Understanding}
3D scene comprehension spans compositional reasoning, spatial inference, and multi-step logical composition.
Benchmarks such as CLEVR3D \cite{yan2023comprehensive} and Ref-CLEVR \cite{liu2019clevr} examine object relations and attributes under controlled programs.
Beyond compositional QA, the broader 3D literature covers semantic segmentation, detection, and scene reconstruction
(e.g., Dense Multimodal Alignment \cite{li2024dense}) and robotics-oriented reasoning about occlusion and affordances (e.g., Dream2Real \cite{kapelyukh2024dream2real}).
\textbf{IllusionBench} \cite{hemmat2024hidden} complements these by isolating \emph{abstract shape recognition} under visual confounds,
revealing that VLMs often rely on appearance shortcuts.
\textbf{PersianClevr} extends this line toward \emph{3D compositional reasoning} with controlled variation in viewpoint, occlusion, and texture,
and adds a bilingual (EN/FA) axis to analyze language–vision interactions.

\subsection{Persian-Language Contributions in Scene Understanding}
Though most 3D scene understanding research has been conducted in English, recent efforts have begun to develop VLM resources for Persian.
ParsVQA-Caps \cite{mobasher2022parsvqa} established a baseline for Persian VQA and captioning, highlighting linguistic challenges in multimodal settings.
\textbf{MEENA} \cite{ghahroodi2025meena} introduces \emph{multimodal–multilingual educational exams} with $n$-level assessment, expanding coverage of Persian in evaluation and enabling controlled difficulty scaling across tasks. Beyond general Persian multimodal benchmarks, studies such as \emph{Persian in a Court} \cite{farsi2025persian} probe model disparities between Persian and high-resource languages.
Yet, dedicated \emph{3D} Persian benchmarks remain scarce, underscoring the need for datasets that explicitly test compositional, spatial, and logical reasoning under controlled 3D scenes—precisely the gap addressed by PersianClevr.

\subsection{3D Question Answering from 2D Images}
Recovering 3D spatial information from single images for QA has progressed from early 2D relation extraction to multi-view and 3D-aware approaches. 3D-Aware VQA targets part, pose, and occlusion queries using multimodal cues \cite{wang20243d}, while contrastive pretraining aligns 2D images, 3D point clouds, and text to improve scene grounding (Multi-CLIP \cite{delitzas2023multi}; CLIP-Guided Pretraining for 3D QA \cite{parelli2023clip}). On the data side, ScanQA introduces real-scene spatial QA expressly designed to bridge 2D–3D reasoning \cite{azuma2022scanqa}. Together, these directions—paired with scaling vision–language models—push toward holistic 3D QA from predominantly 2D evidence \cite{wang20243d,delitzas2023multi,parelli2023clip,azuma2022scanqa}.

\subsection{Compositional and 3D Understanding Tasks}
Compositional 3D reasoning spans object–attribute queries, relations, and spatial inference. CLEVR3D and Ref-CLEVR evaluate relational and reference understanding under controlled programs \cite{yan2023comprehensive,liu2019clevr}. Beyond QA, broader 3D understanding includes semantic segmentation, detection, and reconstruction, explored via dense multimodal alignment \cite{li2024dense}. For robotics-oriented settings, reasoning under occlusion and learning object affordances are central (e.g., Dream2Real) \cite{kapelyukh2024dream2real}. These benchmarks and tasks jointly chart the capabilities required for robust multimodal systems operating in real environments \cite{yan2023comprehensive,liu2019clevr,li2024dense,kapelyukh2024dream2real}.

%% file: sections/dataset.tex
\begin{table*}[t]
    \centering
    \footnotesize
    \setlength{\tabcolsep}{6pt}
    \begin{tabularx}{\textwidth}{@{}l *{3}{>{\centering\arraybackslash}X}@{}}
        \toprule
        \textbf{Dataset} &
        \textbf{\makecell{Object\\Complexity}} &
        \textbf{\makecell{Texture\\Complexity}} &
        \textbf{\makecell{Scene\\Complexity}} \\
        \midrule
        CLEVR \cite{johnson2017clevr}                 & Simple  & Simple   & Simple \\
        CLEVR-Humans \cite{johnson2017clevr}      & Simple  & Simple   & Simple \\
        Super-CLEVR \cite{li2023super}                & Complex & Moderate & Complex \\
        ClevrTex \cite{karazija2021clevrtex}          & Simple  & High     & Moderate \\
        \bottomrule
    \end{tabularx}
    \caption{Complexity comparison across CLEVR, CLEVR-Humans (human-written questions over CLEVR images), Super-CLEVR, and ClevrTex.}
    \label{tab:dataset_comparison}
\end{table*}

As previously discussed, proposing the PersianClevr-Bench for vision-language models on multilingual 3D scene understanding comprises several key steps.

\subsection{Dataset Gathering and Preparation}
We construct a multi-task English 3D scene-understanding benchmark by integrating three established datasets—CLEVR, Super-CLEVR, and ClevrTex \cite{johnson2017clevr, li2023super, karazija2021clevrtex}. These datasets differ in visual complexity and object variability: CLEVR offers simple geometric objects with controlled attributes for evaluating compositional reasoning; Super-CLEVR introduces more complex 3D vehicle models that enable examination of domain shifts; and ClevrTex adds diverse, richly detailed textures that broaden the visual variability of the benchmark. 

To ensure that the resulting benchmark functions as an evaluation-oriented resource, we categorize all samples based on their reasoning objectives and visual characteristics, then sample the final benchmark to maintain balanced coverage across reasoning types and dataset variants. This categorization supports a comprehensive set of 3D reasoning skills—including attribute identification, counting, comparison, spatial relations, and logical composition \cite{Shnitzer2023Large, johnson2017clevr}. Microsoft Phi-3.5 \cite{abdin2024phi} serves as the base model for guiding this categorization process, and the combined visual diversity of the datasets provides a broad and controlled foundation for constructing the benchmark (see Appendix~\ref{app:data}).

\subsubsection{Question Generation}
Because ClevrTex \cite{karazija2021clevrtex} lacks question–answer annotations, we synthesized QA pairs for our sampled subset using the \texttt{o3} model, conditioning on each image and only \emph{high-level} scene metadata (e.g., category such as \texttt{outd}) while deliberately omitting fine-grained attributes (size, position, geometry) to force reliance on visual evidence and better probe 3D understanding. We employed few-shot prompting with a small set of illustrative exemplars drawn from other sources in the benchmark to enforce a consistent reasoning format and encourage diverse, compositional question types. All QA were first produced in English and then translated into Persian to ensure linguistic parity, and the resulting answers serve as the ground-truth references used in our evaluations (see Section~\ref{sec:dataset-eval}), yielding a coherent bilingual extension of ClevrTex aligned with the broader PersianClevr framework.

\subsubsection{Dataset Translation}
Thus far, the assembled dataset is entirely in English. To create a bilingual benchmark, we translated the full corpus into Persian and merged it with the original, yielding a multilingual 3D scene-understanding suite. Translation in this setting is non-trivial: questions encode compositional programs (attributes, relations, counting, logic), Persian exhibits morphological and word-order divergences from English, and several cues (e.g., left/right under changing viewpoints, material vs.\ texture terms, digit systems) must remain semantically and programmatically consistent with the images. To address this challenge, we employed \emph{GPT-O3}, a reasoner model, to produce high-fidelity Persian translations aligned with the original QA semantics and answer formats. We used constrained JSON I/O with schema checks (one-word answers when required, fixed label inventories), numeric/orthographic normalization for Persian digits, and invariants on entity sets (color/shape/material/size) to maintain exact correspondence with the underlying scene programs. Automatic consistency guards (back-translation spot checks, contradiction tests, and answerability checks against the scene/program) were followed by targeted human post-editing on flagged items.

\subsubsection{Model Answer Generation}
We generated model answers in both Persian and English with language-specific strategies. For the {Persian} split, we used {GPT-4o} and {Gemini-2 Flash} under {zero-shot} and {few-shot} prompting, yielding four answer sets per image–question pair. In zero-shot, the prompt contained only the question and image with an explicit {one-word} answer constraint and no explanations. In few-shot, we prepended a small set of category-matched exemplars (each with an image, Persian question, and correct one-word answer), using disjoint images to avoid leakage, then queried the target under the same one-word constraint. For the {English} split, answers were produced {only} with {Gemini-2 Flash} in zero-shot; these results serve as a reference for cross-lingual comparison while the benchmark’s primary focus remains Persian (see Section~\ref{sec:dataset-eval}).





\subsection{Dataset Statistics}

The \textsc{PersianClevr} benchmark contains 40{,}000 question--answer pairs: 30{,}000 English examples generated using the methods in Section~\ref{sec:dataset}, and 10{,}000 Persian examples. Of these, 10{,}000---across both languages---include model-generated answers used specifically for evaluation. Our experiments focus on the 10{,}000-question Persian subset, which corresponds to 4{,}944 images and spans 49 question families. Each question is linked to a functional program averaging 10.96 steps (median 10, maximum 24), reflecting varied reasoning complexity. Question lengths remain concise, averaging 15.76 tokens in English and 14.05 in Persian.

The dataset covers a wide range of reasoning skills, often combining several within a single question. In the evaluated subset, comparison appears most frequently with 5{,}084 questions (72.6\%), followed by counting in 4{,}826 (68.9\%). Spatial reasoning occurs in 2{,}464 examples (35.2\%), while attribute identification and logical operations are present in 1{,}101 (15.7\%) and 526 (7.5\%) questions, respectively. This distribution highlights the benchmark’s emphasis on compositional, multi-step reasoning across complex 3D scenes.

\subsection{Dataset Difficulty}
We characterize difficulty along three axes—{object/shape complexity}, {texture complexity}, and {scene complexity (clutter/occlusion)}—as summarized in Table~\ref{tab:dataset_comparison}. In brief, {CLEVR} is low on all three (simple primitives, clean materials, sparse layouts), {Super-CLEVR} increases difficulty mainly through more complex objects (vehicles) and denser scenes with moderate texture variation, and {ClevrTex} keeps simple geometry but introduces {high} texture diversity with moderate scene clutter. We use this gradation when interpreting domain-wise results (shapes/vehicles/textures) and analyzing error patterns across languages and categories.

\subsection{Experiment Overview}

\paragraph{Models and language coverage.}
For the evaluation phase, all model-generated answers in both Persian and English were assessed using the \texttt{GPT-4o-mini} model. This configuration ensures a consistent and unbiased evaluation protocol across languages and models. Because reliable open-source VLMs with robust Persian (FA) instruction-following and answer-formatting capabilities are still limited, our primary focus remained on the Persian split. The evaluation therefore centers on comparing the model-generated Persian answers with their English counterparts to assess cross-lingual visual reasoning consistency.

\paragraph{Preprocessing.}
Prior to evaluation, all answers underwent a standardized preprocessing pipeline to ensure fairness and lexical uniformity across languages. For both Persian and English subsets, all numerical values were converted to their textual equivalents (e.g., “3” → “Persian word for three” and “3” → “three”) to eliminate format-based discrepancies.  
Additionally, for binary and logical responses, a normalization procedure was applied to unify synonymous affirmative and negative expressions under a single canonical token. 
Two normalizations were applied for English and Persian, where positive expressions (\textit{yes}, \textit{correct}, \textit{true}, \textit{right}) were standardized as \textit{yes}, and negative expressions (\textit{no}, \textit{incorrect}, \textit{false}, \textit{wrong}, \textit{not true}, \textit{not correct}) were standardized as \textit{no}.  
This preprocessing ensured language-consistent evaluation and minimized semantic ambiguity in scoring.

\paragraph{Evaluation settings.}
We consider two evaluation settings: (i) \emph{Zero-shot 3D understanding}, where the model receives only the scene image and a task instruction with no exemplars; and (ii) \emph{In-context learning (ICL, Persian-only)}, where we prepend a small number of task-aligned exemplars (“shots”) to the prompt so the model can infer the expected reasoning style and answer format. In ICL, exemplars are category-matched (same reasoning family as the query) and use disjoint images to prevent leakage; they are formatted to make the typically one-word answer explicit.

\begin{figure}[H]
  \centering
  \includegraphics[width=\linewidth]{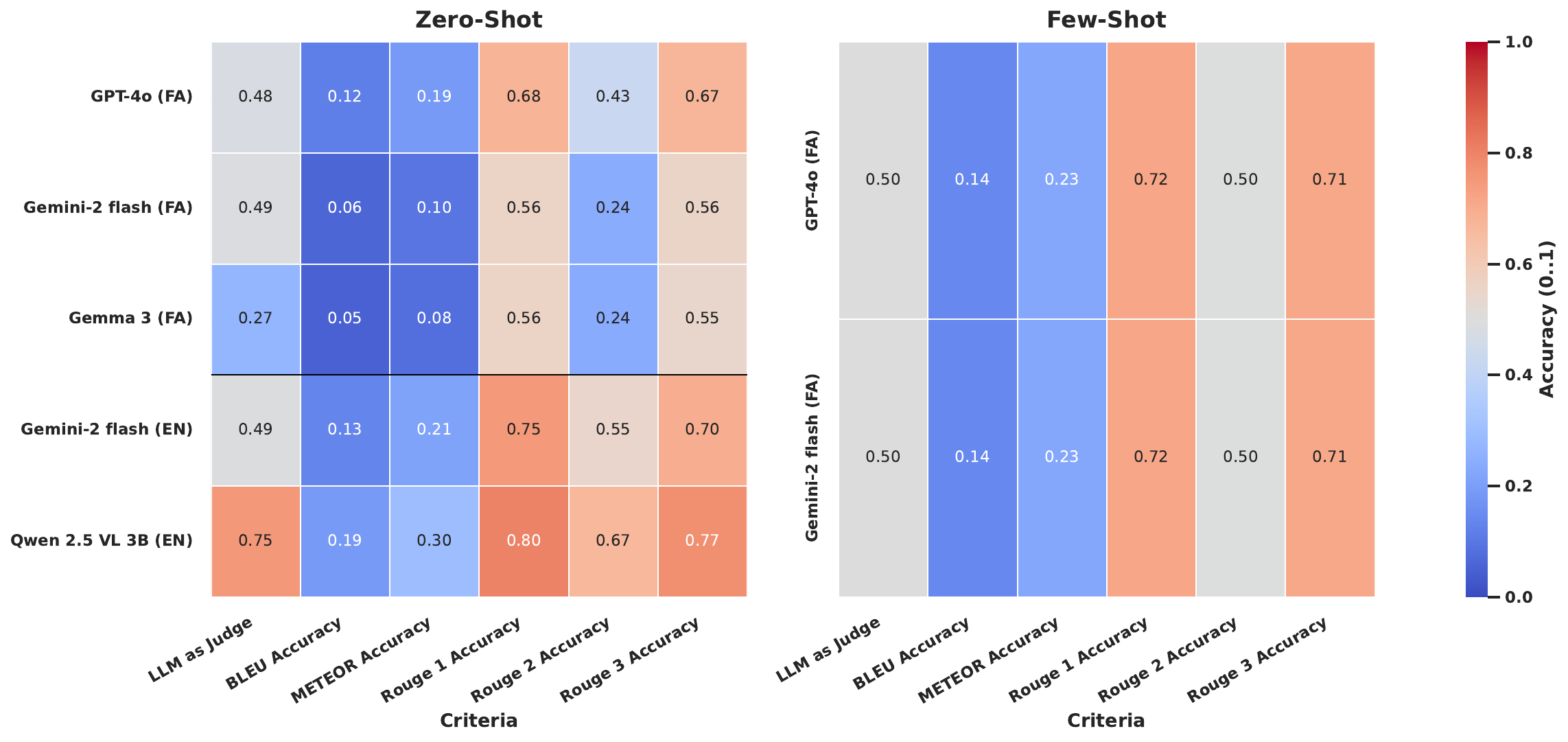}
  \caption{Comparison of model accuracies across evaluation metrics in zero-shot and few-shot settings.}
  \label{fig:Evaluation}
\end{figure}



%% file: sections/experiments.tex
\subsection{Experimental Setup}
We evaluate instructed VLMs under two prompting tracks denoted by
$\mathcal{T}_0$ (Zero-shot) and $\mathcal{T}_5$ (Few-shot with $K{=}5$ exemplars).
Let $\mathcal{S}=\{\text{CLEVR},\text{Super-CLEVR},\text{ClevrTex}\}$ and
$\mathcal{L}=\{\text{en},\text{fa}\}$.
Each source $S\in\mathcal{S}$ provides a set of image–question–answer triples in language $\ell$ given by
\begin{equation}
\mathcal{D}_{S,\ell} = \big\{(x_i, q_{i,\ell}, a_{i,\ell})\big\}_{i=1}^{n_{S,\ell}} .
\label{eq:data-split}
\end{equation}
The pooled zero-shot test set is
\begin{equation}
\mathcal{D}_{\mathrm{ZS},\ell} = \bigcup_{S\in\mathcal{S}} \mathcal{D}_{S,\ell} .
\label{eq:zs-pool}
\end{equation}
An instructed VLM $f_\theta$ maps images and text prompts to answers. In $\mathcal{T}_0$ we apply a language-specific instruction template $\tau_\ell(\cdot)$ and predict as
\begin{equation}
\hat a_{i,\ell}^{(0)} = f_\theta\!\big(x_i, \tau_\ell(q_{i,\ell})\big) .
\label{eq:zs-pred}
\end{equation}
In $\mathcal{T}_5$ we prepend a fixed, category-matched exemplar set
$\mathcal{E}_{S,c,\ell}^{(5)}=\{(x_j^{(k)},q_{j,\ell}^{(k)},a_{j,\ell}^{(k)})\}_{k=1}^{5}$ and construct the prompt with $\Phi_\ell(\cdot,\cdot)$
\begin{equation}
\hat a_{i,\ell}^{(5)} = f_\theta\!\big(x_i, \Phi_\ell(\mathcal{E}_{S,c,\ell}^{(5)}, q_{i,\ell})\big) .
\label{eq:fs-pred}
\end{equation}
Equations~\eqref{eq:data-split}–\eqref{eq:fs-pred} define the datasets and predictors used throughout.

\subsection{Evaluation}
\label{sec:dataset-eval}
We report BLEU-2 \cite{papineni2002bleu}, METEOR \cite{banerjee2005meteor}, ROUGE-1/2/3 \cite{lin2004rouge}, and an auxiliary LLM-as-a-Judge score following \cite{liu2023geval,zheng2023mtbench}.
For the judge, item $i$ in language $\ell$ receives $J(a_{i,\ell}, \hat a_{i,\ell}; q_{i,\ell}) \in \{0,\dots,100\}$ and we aggregate via
\begin{equation}
\overline{\mathrm{Judge}}(\ell) = \frac{1}{N_\ell} \sum_{i=1}^{N_\ell} \frac{J(a_{i,\ell}, \hat a_{i,\ell}; q_{i,\ell})}{100} .
\label{eq:judge-mean}
\end{equation}
We reference Eq.~\eqref{eq:judge-mean} when reporting judge means per language. All metrics use shared normalization (case, whitespace, Persian/Arabic digits).

\subsection{Zero-shot Results and Model Inventory (\texorpdfstring{$\mathcal{T}_0$}{T0})}
\paragraph{Persian (fa).}
We evaluate \textbf{GPT-4o}, \textbf{Gemini-2 Flash}, and open-source \textbf{Gemma 3-4B}.
Private VLMs are prioritized for Persian due to the scarcity of strong Persian-capable open models.

\paragraph{English (en).}
We run zero-shot on \textbf{Gemma 3-4B}, \textbf{Gemini-2 Flash}, and \textbf{Qwen-2.5 VL-3B}.

\paragraph{Findings.}
Table~\ref{tab:zero-shot} reports corpus-level means.
Persian private VLMs outperform the small open baseline across BLEU, METEOR, ROUGE, and the judge,
while English zero-shot generally scores higher on overlap metrics. These trends, together with Eq.~\eqref{eq:zs-pred}, motivate adding contextual guidance for Persian.

\begin{table}[t]
\centering
\caption{Zero-shot metrics}
\label{tab:zero-shot}
\footnotesize
\setlength{\tabcolsep}{3.5pt}
\begin{tabularx}{\linewidth}{@{}X *{6}{S[table-format=1.3]} @{}}
\toprule
\textbf{Model} &
\multicolumn{1}{c}{\makecell{\textbf{LLM as}\\\textbf{Judge}}} &
\multicolumn{1}{c}{\makecell{\textbf{BLEU}\\\textbf{Acc.}}} &
\multicolumn{1}{c}{\makecell{\textbf{METEOR}\\\textbf{Acc.}}} &
\multicolumn{1}{c}{\makecell{\textbf{ROUGE-1}\\\textbf{Acc.}}} &
\multicolumn{1}{c}{\makecell{\textbf{ROUGE-2}\\\textbf{Acc.}}} &
\multicolumn{1}{c}{\makecell{\textbf{ROUGE-3}\\\textbf{Acc.}}} \\
\midrule
GPT-4o (FA)         & 0.482 & 0.120 & 0.190 & 0.679 & 0.429 & 0.672 \\
Gemini-2 Flash (FA) & 0.490 & 0.061 & 0.096 & 0.562 & 0.241 & 0.556 \\
Gemma 3 (FA)        & 0.272 & 0.051 & 0.080 & 0.559 & 0.238 & 0.545 \\
Gemini-2 Flash (EN) & 0.495 & 0.135 & 0.214 & 0.747 & 0.547 & 0.697 \\
Qwen 2.5 VL 3B (EN) & 0.751 & 0.189 & 0.297 & 0.802 & 0.668 & 0.774 \\
\bottomrule
\end{tabularx}
\end{table}

\subsection{Few-shot Results (\texorpdfstring{$\mathcal{T}_5$}{T5}; \texorpdfstring{$K{=}5$}{K=5})}
\paragraph{Scope.}
Few-shot is applied to \textbf{Persian} only with \textbf{GPT-4o} and \textbf{Gemini-2 Flash}.
We use five fixed, relevant shots per dataset–category, with disjoint images and one-word answers.

\paragraph{Rationale and construction.}
Given the zero-shot gaps in Table~\ref{tab:zero-shot}, we introduce $\mathcal{T}_5$ to provide light format guidance without any model fine-tuning.
Prediction follows Eq.~\eqref{eq:fs-pred} with a fixed exemplar set per bucket.
As shown in Table~\ref{tab:few-shot}, both GPT-4o and Gemini-2 Flash improve over Persian zero-shot across reported metrics,
which we also summarize via the judge in Eq.~\eqref{eq:judge-mean}.

\begin{table}[t]
\centering
\caption{Few-shot metrics}
\label{tab:few-shot}
\footnotesize
\setlength{\tabcolsep}{3.5pt}
\begin{tabularx}{\linewidth}{@{}X *{6}{S[table-format=1.3]} @{}}
\toprule
\textbf{Model} &
\multicolumn{1}{c}{\makecell{\textbf{LLM as}\\\textbf{Judge}}} &
\multicolumn{1}{c}{\makecell{\textbf{BLEU}\\\textbf{Acc.}}} &
\multicolumn{1}{c}{\makecell{\textbf{METEOR}\\\textbf{Acc.}}} &
\multicolumn{1}{c}{\makecell{\textbf{ROUGE-1}\\\textbf{Acc.}}} &
\multicolumn{1}{c}{\makecell{\textbf{ROUGE-2}\\\textbf{Acc.}}} &
\multicolumn{1}{c}{\makecell{\textbf{ROUGE-3}\\\textbf{Acc.}}} \\
\midrule
GPT-4o (FA)         & 0.504 & 0.143 & 0.226 & 0.719 & 0.499 & 0.714 \\
Gemini-2 Flash (FA) & 0.504 & 0.143 & 0.226 & 0.719 & 0.499 & 0.714 \\
\bottomrule
\end{tabularx}
\end{table}

%% file: sections/discussion.tex
Evaluations on PersianCLEVR reveal that instructed VLMs demonstrate promising multimodal understanding yet continue to struggle when tasks require full three-dimensional reasoning or multi-step logic.  
As shown in Table~\ref{tab:zero-shot}, models achieve moderate performance under the zero-shot condition, with BLEU and METEOR scores generally ranging in the lower to middle bands, and an average semantic evaluation (LLM-as-Judge) below 0.50.  
When few-shot examples are provided (Table~\ref{tab:few-shot}), all models show modest but consistent improvement, BLEU and METEOR scores increase slightly, while the LLM-as-Judge metric rises above 0.50.  
These gains confirm that exposure to examples helps models generate more structured responses, though not necessarily deeper reasoning.  
Across both languages, a noticeable gap remains between lexical and semantic metrics, showing that while outputs often appear fluent, they do not always reflect accurate reasoning.

\subsection{Attributes}
When objects are clearly visible and distinct, models identify properties such as shape, color, material, and size with reliable accuracy.  
Performance trends remain steady across both evaluation settings in Tables~\ref{tab:zero-shot} and~\ref{tab:few-shot}, suggesting that attribute recognition is one of the stronger and more stable aspects of multimodal understanding.  
However, accuracy declines when an attribute must be inferred through relational phrasing, e.g., “the object next to…” or “behind the cube.”  
This indicates that although visual features are recognized effectively, connecting them with spatial context is still a source of error.  
The small difference between lexical and semantic scores supports the observation that errors are mainly due to incomplete spatial grounding rather than linguistic variability.

\subsection{Counting and Comparison}
Counting tasks perform well for small quantities and simple visual scenes but degrade as complexity increases.  
Comparative questions (greater/less/equal) emphasize this limitation: even small errors in counting can reverse the final answer.  
As indicated by the improvements between Table~\ref{tab:zero-shot} and Table~\ref{tab:few-shot}, BLEU and METEOR scores rise slightly in the few-shot setting, showing that examples assist models in recognizing basic numeric patterns.  
Nevertheless, the improvements remain marginal, suggesting that models still find it difficult to maintain object tracking and accurate set representations when multiple visual and spatial references overlap.

\subsection{Spatial Relations}
Spatial reasoning continues to be the most challenging component of 3D understanding.  
Questions involving depth, occlusion, or multiple reference points result in the largest drop in accuracy.  
Although Table~\ref{tab:few-shot} shows small lexical gains compared with Table~\ref{tab:zero-shot}, these changes likely reflect better wording rather than genuine reasoning progress.  
The results suggest that models rely heavily on planar, two-dimensional cues, interpreting relations such as “in front of” or “behind” based on visible layout rather than true spatial depth.  
This leads to partially correct but semantically incomplete answers, confirming that current architectures still lack explicit volumetric reasoning mechanisms.

\subsection{Logical Composition}
Questions combining several reasoning steps, like conjunctions, disjunctions, or negations, expose limited compositional structure within current models.  
While responses often include correct elements, they rarely satisfy all components of a question simultaneously.  
This trend is visible in both zero-shot and few-shot metrics (Tables~\ref{tab:zero-shot} and~\ref{tab:few-shot}), where lexical scores show modest improvements but semantic consistency lags behind.  
These findings highlight the difficulty models face in connecting perception with higher-order symbolic reasoning, showing that lexical overlap alone is not a reliable measure of logical accuracy.

\subsection{Cross-Lingual Behavior}
Matched zero-shot evaluations favor English on BLEU/METEOR, while the semantic judge differs only slightly (from just under to slightly above 0.50; Table~\ref{tab:zero-shot}). This suggests the disparity is driven more by script, tokenization, and morphology than core reasoning. Overall, lexical metrics are sensitive to language form, whereas semantic scoring better reflects multilingual reasoning.


\subsection{Effect of In-Context Learning}
Few-shot prompting yields modest but consistent improvements, with BLEU, METEOR, and LLM-as-Judge scores rising slightly (Tables~\ref{tab:zero-shot} and~\ref{tab:few-shot}), especially for attribute identification and counting. These gains mainly reflect better alignment with task phrasing rather than true reasoning advances. Spatial and logical questions remain difficult due to their reliance on multi-relation integration and depth cues, showing that current instructed VLMs still act largely as two-dimensional describers whose coherence breaks under compositional or geometric demands. Meaningful progress requires explicit 3D signals such as depth or multi-view supervision and evaluation metrics focused on reasoning accuracy, and future benchmarks should incorporate lexical and semantic measures along with controlled spatial variation to better assess genuine multi-modal reasoning.

%% file: appendix/dataset.tex
\subsection{Dataset Categorization}
PersianClevr is a multi-modal bilingual 3D scene understanding benchmark in 5 different categories:
attribute identification, counting, comparison, spatial relationships, and logical operations:
\paragraph{Attribute Identification}
Questions in this category test the ability to isolate and recognize properties of individual objects. This assesses perceptual abilities related to object recognition (identifying cubes, spheres, cylinders), attribute extraction (determining color, size, material, and shape), and focused attention to the relevant object while ignoring other parts of the image.

\paragraph{Counting}
Moving beyond simple object recognition, counting questions require object localization (identifying the positions of multiple objects), filtering or selection (applying criteria based on attributes to select a subset of objects), and quantity reasoning (determining the number of selected objects, demonstrating numerical understanding).

\paragraph{Comparison}
Comparison questions necessitate attribute identification and/or counting, but also working memory (temporarily storing information), relational reasoning (evaluating relationships between attributes or counts), and value retrieval (recalling and comparing information from memory). This includes determining if values or quantities are equal or unequal.

\paragraph{Spatial Relationships}
This category tests understanding of geometric relationships, requiring spatial understanding (interpreting spatial prepositions), relative positioning (determining the position of one object relative to another), and spatial reasoning (inferring spatial relationships, which may not be immediately obvious). The 3D relationships are dependent on the camera's viewpoint.

\paragraph{Logical Operations}
The most complex category, logical operations demands decomposition (breaking a question into subtasks), compositional reasoning (combining the results according to logical operators like AND or OR), abstract reasoning (reasoning over object attributes and relationships) and multi-step inference (performing sequences of reasoning steps).

After categorizing the dataset into the defined categories, we balanced the number of samples in each category to ensure a fair and comprehensive benchmark across all objectives.

\subsection{ClevrTex Question Generation}
ClevrTex introduces more complex textures to the objects in each scene, but it lacks corresponding questions for these scenes, rendering it fully unsupervised. To address this limitation, we incorporated a synthetic data generation step to create a supervised multi-modal dataset based on ClevrTex. This enriched dataset was then integrated into our proposed PersianClevr.

\subsection{Licenses and Terms of Use}
\label{sec:licenses}
We respect and inherit the licenses of all upstream sources used to build \textit{PersianClevr}. Below we list the license for each dataset we directly use to compose our benchmark splits.

\begin{table}[h]
\centering
\footnotesize
\setlength{\tabcolsep}{6pt}
\begin{tabular}{@{}ll@{}}
\toprule
\textbf{Dataset} & \textbf{License / Terms} \\
\midrule
\textbf{CLEVR} & Creative Commons Attribution 4.0 (CC BY 4.0)\footnote{\url{https://cs.stanford.edu/people/jcjohns/clevr/}} \\
\textbf{Super-CLEVR} & See project \texttt{LICENSE} for current terms (repository release)\footnote{\url{https://github.com/Lizw14/Super-CLEVR}} \\
\textbf{ClevrTex} & Creative Commons Attribution 4.0 (CC BY 4.0)\footnote{\url{https://openreview.net/forum?id=vlHL5V0ruu}} \\
\bottomrule
\end{tabular}
\caption{Licenses for upstream datasets used to construct \textit{PersianClevr}. We redistribute only our QA/translation annotations and do not mirror upstream imagery or meshes; users must comply with original licenses.}
\label{tab:licenses}
\end{table}

\paragraph{Notes.}
(1) We release only derived QA pairs and Persian translations; original images remain governed by their upstream licenses. (2) Super-CLEVR’s repository contains a \texttt{LICENSE} file that governs code and release assets; consult the repository for the most up-to-date terms. (3) For completeness, external datasets cited but not used to build our splits include \textit{ScanQA} (CC BY-NC-SA 3.0) and \textit{MEENA (PersianMMMU)} (CC BY-ND), which we reference in related work and comparisons.


\begin{sidewaystable*}[p]
\centering
\renewcommand{\arraystretch}{1.06}
\setlength{\tabcolsep}{4pt}
\small 

\begin{tabular}{@{}p{2.8cm}p{2.2cm}p{2.2cm}p{3.0cm}p{3.6cm}p{1.2cm}p{1.25cm}p{1.1cm}@{}}
\toprule
\textbf{Dataset} & \textbf{Modality} & \textbf{Language(s)} & \textbf{Task} & \textbf{Size (approx)} & \textbf{Open} & \makecell[l]{\textbf{Numeric}\\\textbf{UI}} & \makecell[l]{\textbf{Diff./}\\\textbf{Trap?}} \\
\midrule
\textbf{PersianClevr} & Img (Synth) & English, Persian & 3D visual reasoning (bilingual VQA) & $\sim$12k images, $\sim$40k QA pairs & Planned & Yes & Yes \\
CLEVR & Img (Synth) & English & 3D VQA (compositional reasoning) & 100k images, $\sim$1M QA pairs & Yes & Yes & Yes \\
Super-CLEVR & Img (Synth) & English & 3D VQA (domain robustness) & 30k images, $\sim$600k QA pairs & Yes & Yes & Yes \\
ClevrTex & Img (Synth) & -- & Unsupervised multi-object segmentation & 60k images (50k train + 10k test) & Yes & N/A & N/A \\
ParsVQA-Caps & Img (Real) & Persian (+English) & Multilingual VQA \& captioning & Few thousand images; human and template QA & Yes & Yes & No \\
ScanQA & 3D (RGB-D) & English & 3D spatial QA (real scenes) & 800 scenes; $>$41k Q--A pairs & Yes & Yes & No \\
Multi-CLIP & 2D+3D & English & Pre-training (2D--3D contrastive VL) & Uses existing 3D scene data & N/A & N/A & N/A \\
CLIP-Guided 3D QA Pretraining & 2D+3D & English & Pre-training (VL for 3D QA) & Uses existing 2D/3D data & N/A & N/A & N/A \\
CLEVR3D & 3D (Point clouds) & English & 3D VQA (compositional) & 8{,}771 3D scenes; $\sim$171k Qs & Yes & Yes & Yes \\
CLEVR-Ref+ & Img (Synth) & English & Referring expression comprehension & 100k+ synthetic images & Yes & No & Yes \\
Super-CLEVR-3D & Img (Synth) & English & 3D-aware VQA (parts, poses) & 30k images; new part/pose Qs & Yes & Yes & Yes \\
MEENA (PersianMMMU) & Img (Real + Diagram) & Persian, English & Multilingual VQA (scientific, reasoning, educational) & $\sim$10k Qs (7.5k Persian, 3k English); image-based MCQs & Yes & Yes & Yes \\
\bottomrule
\end{tabular}

\caption{Comparison of multimodal datasets for visual reasoning and VQA tasks (without notes column).}
\label{tab:datasets}
\end{sidewaystable*}

\begin{figure}[htbp]
  \centering
  \includegraphics[width=\linewidth]{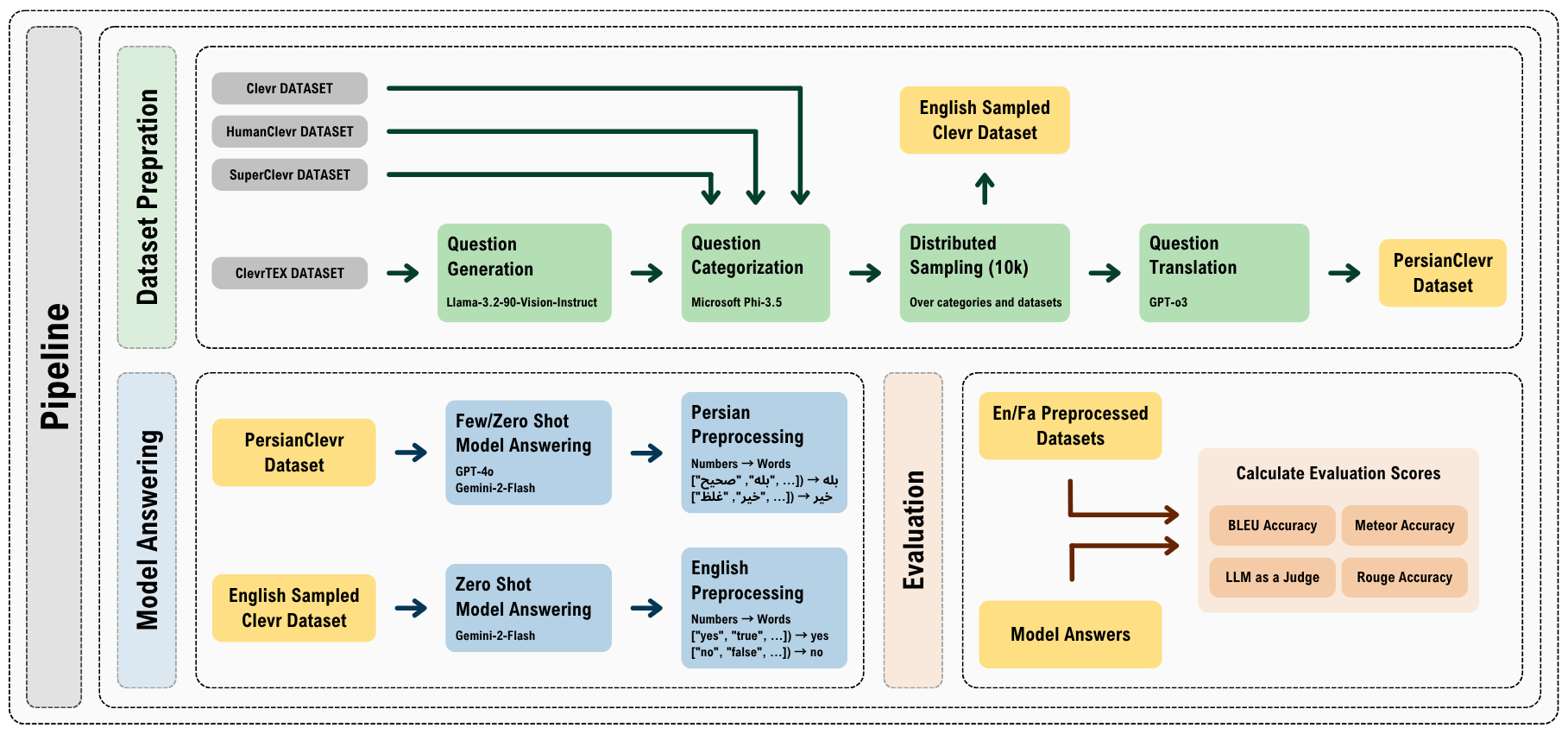}
  \caption{Overview of the dataset generation, model answering, and evaluation pipeline, showing how multiple PersianClevr dataset is processed, translated, and used to evaluate English and Persian visual question-answering models with automated and LLM-based scoring.}
  \label{fig:pipeline}
\end{figure}

\begin{figure}[t]
  \centering
  \includegraphics[width=\linewidth]{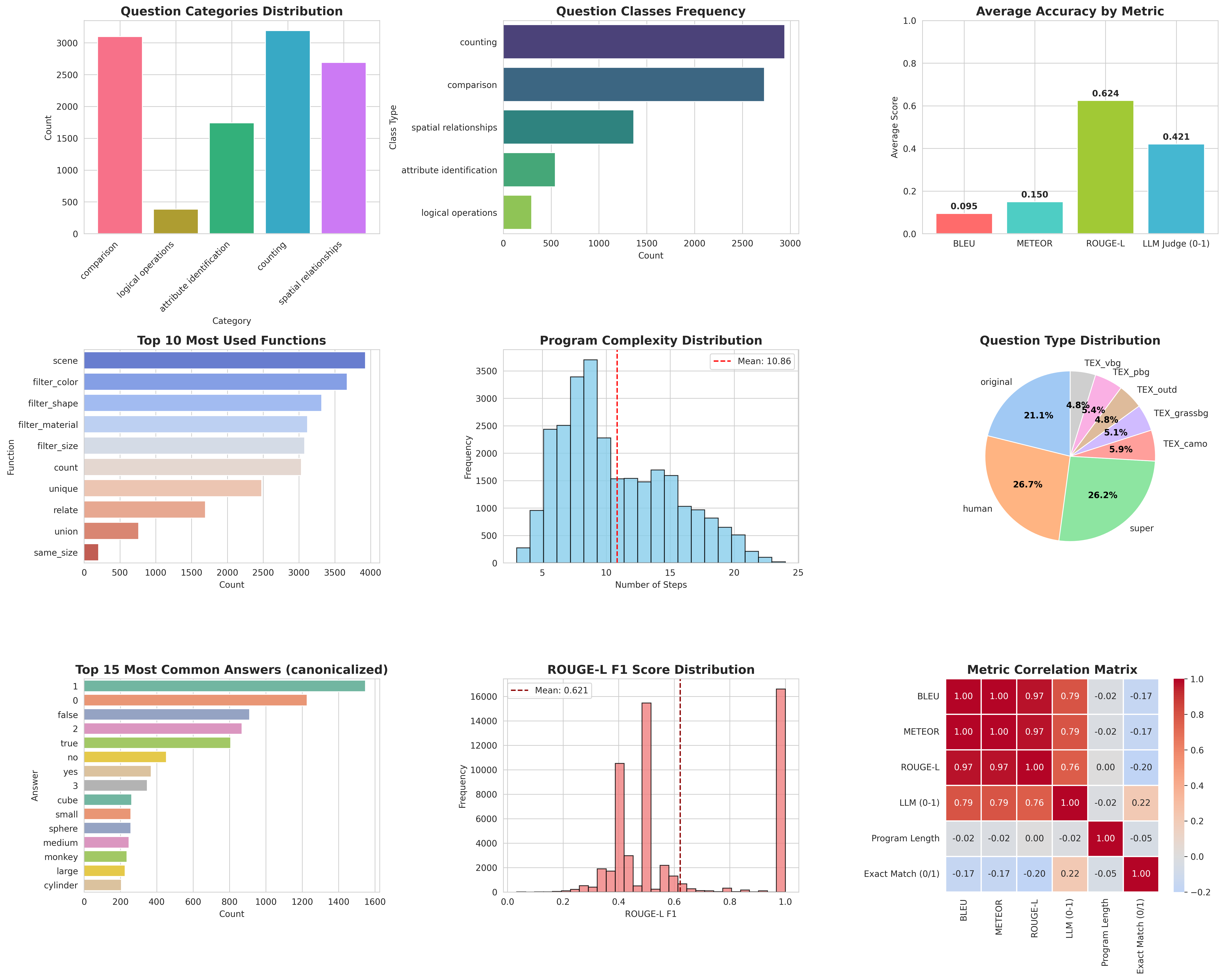}
  \caption{Summary of dataset characteristics and performance statistics for the Persian subset.}
  \label{fig:statistics_fa}
\end{figure}

\begin{figure}[t]
  \centering
  \includegraphics[width=\linewidth]{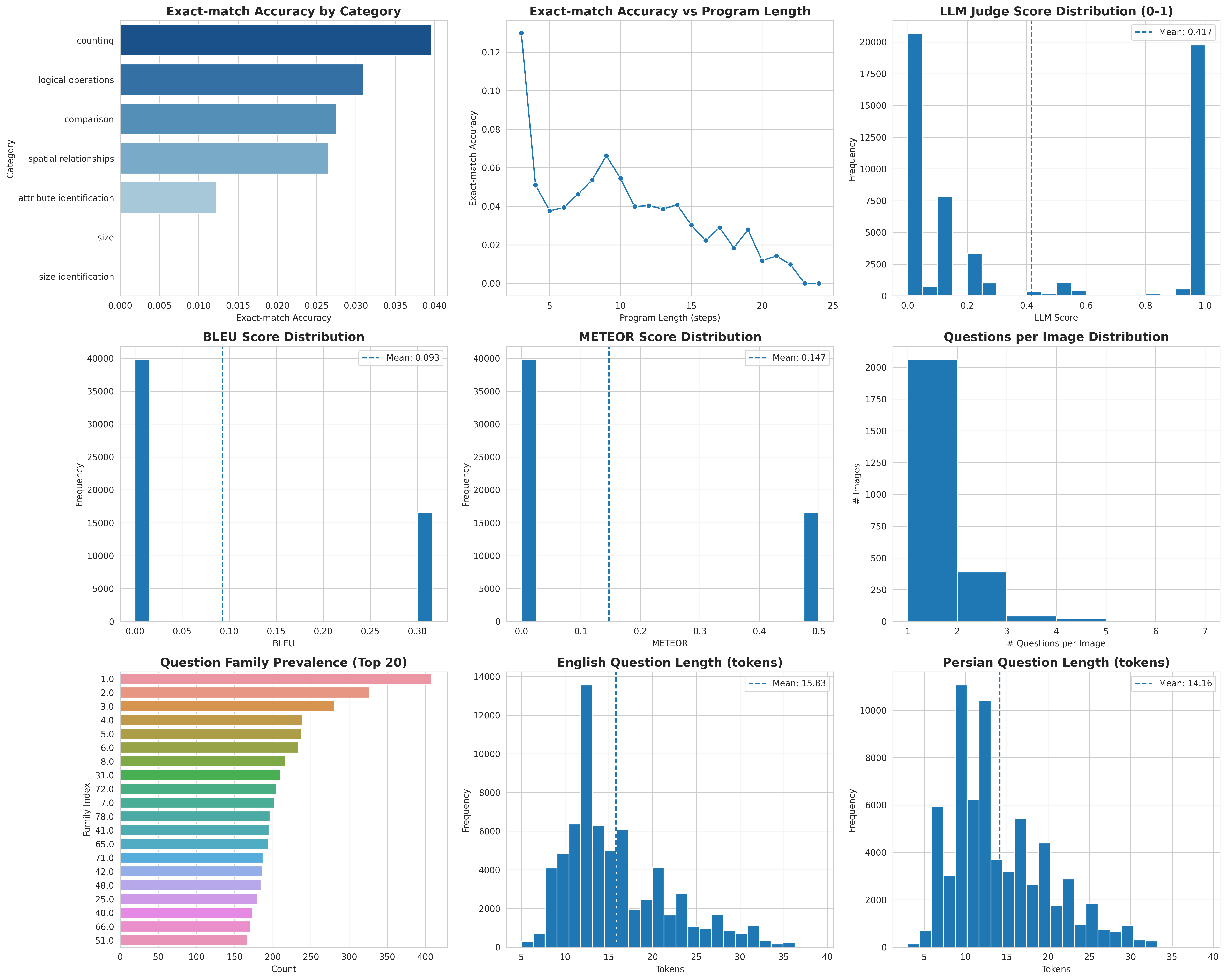}
  \caption{Additional analysis of accuracy trends and distributional properties for the Persian subset.}
  \label{fig:statistics_extra_fa}
\end{figure}

\begin{figure}[t]
  \centering
  \includegraphics[width=\linewidth]{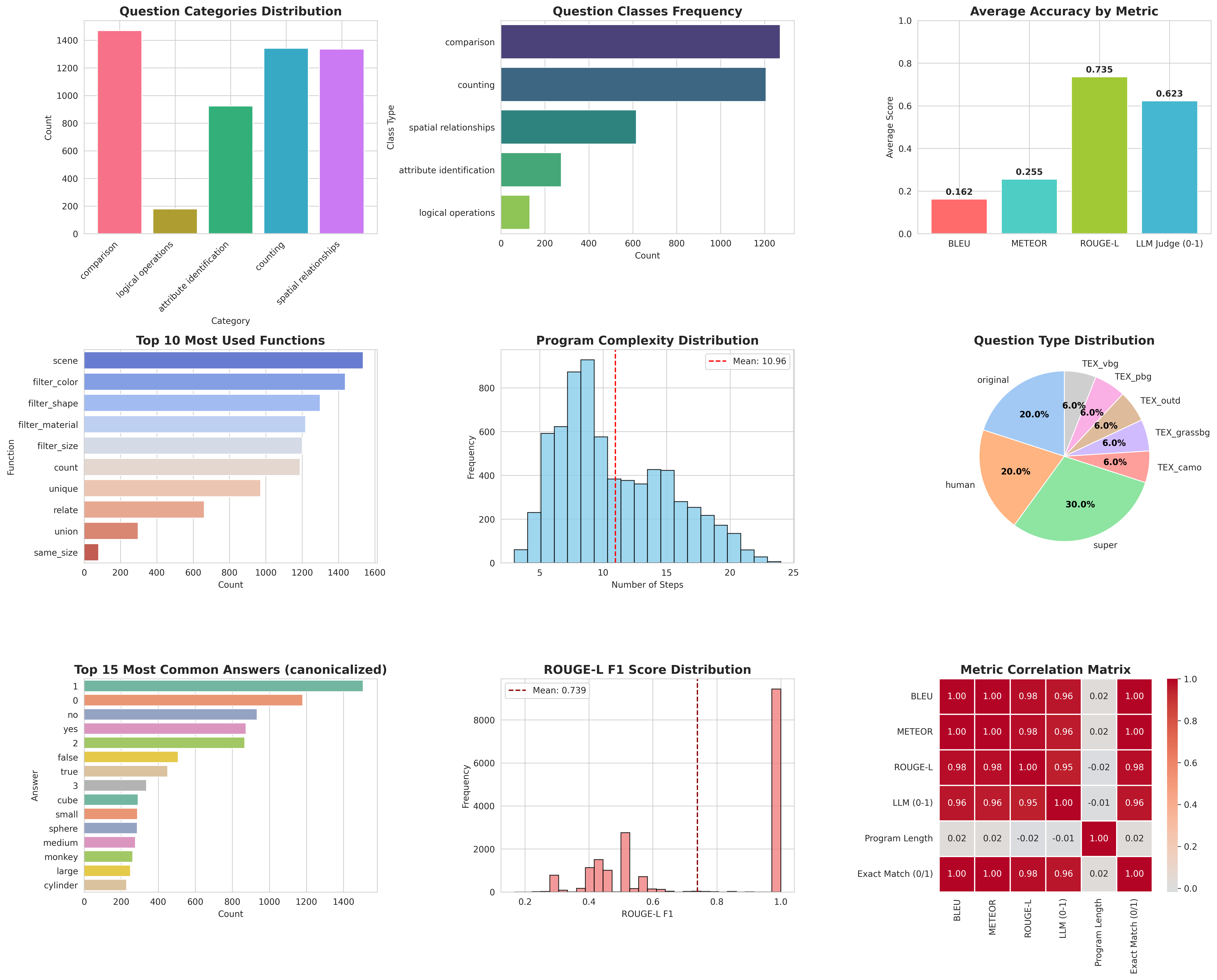}
  \caption{Summary of dataset characteristics and performance statistics for the English subset.}
  \label{fig:statistics_en}
\end{figure}

\begin{figure}[t]
  \centering
  \includegraphics[width=\linewidth]{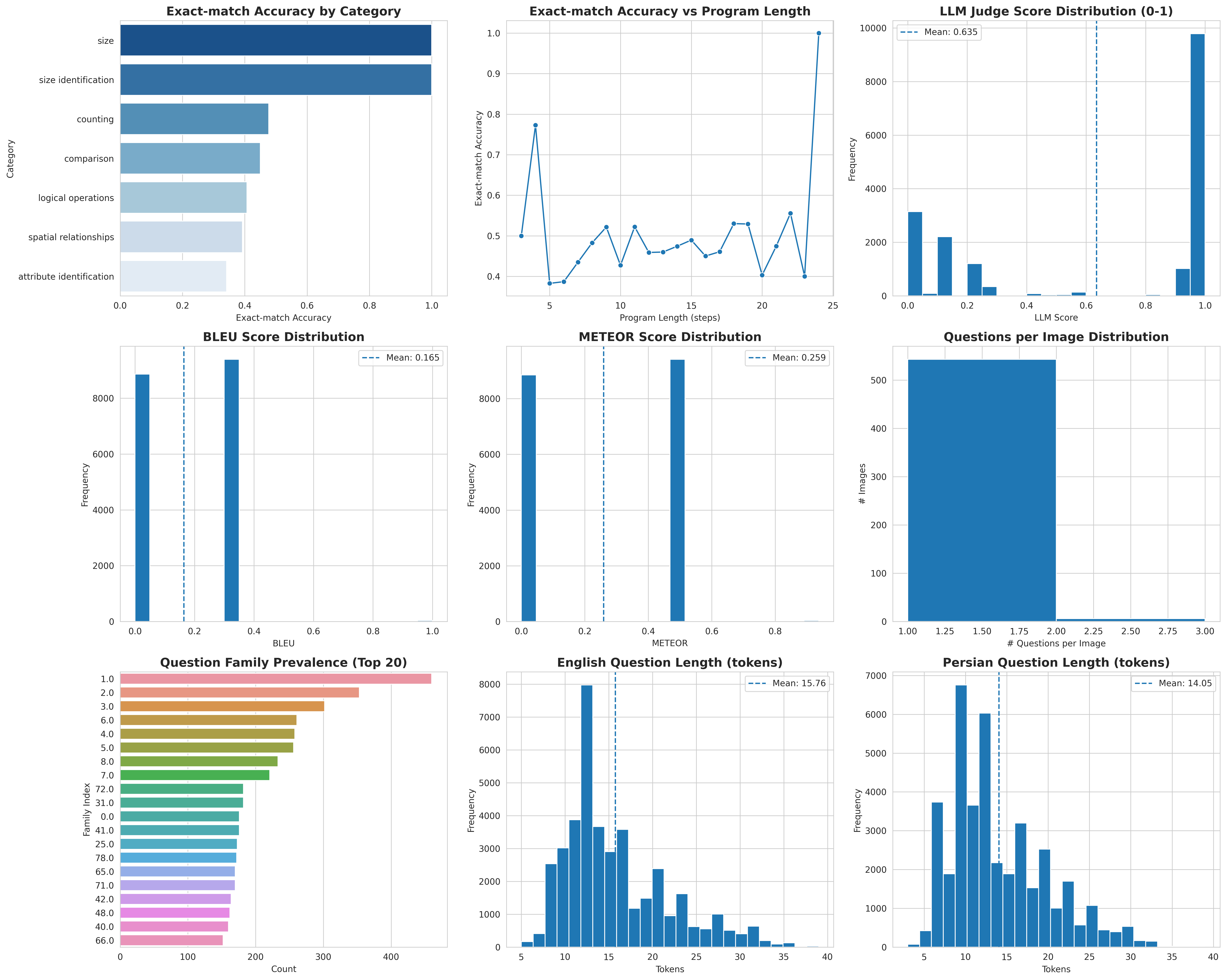}
  \caption{Additional analysis of accuracy trends and distributional properties for the English subset.}
  \label{fig:statistics_extra_en}
\end{figure}

%% file: appendix/evaluation.tex
\subsection{Traditional Evaluation Metrics}
\paragraph{\textbf{BLEU}}
BLEU (Bilingual Evaluation Understudy) \citep{papineni2002bleu} is a precision-based metric that evaluates translation quality by measuring the overlap of n-grams between the candidate translation and reference translations. The BLEU score is computed using the equation\ref{eq2}.
\begin{equation}
\text{BLEU} = BP \times \exp \left( \sum_{n=1}^{N} w_n \log p_n \right)
\label{eq2}
\end{equation}
where $BP$ is the brevity penalty, $p_n$ is the precision of n-grams, and $w_n$ are weights assigned to different n-gram orders.

\paragraph{\textbf{METEOR}}
METEOR (Metric for Evaluation of Translation with Explicit ORdering) \citep{banerjee2005meteor} is a recall-oriented metric that considers synonym matching and stemming, making it more robust than BLEU in some cases. The METEOR score is computed using the equation \ref{eq3}
\begin{equation}
\text{METEOR} = F_{mean} \times (1 - P_{penalty})
\label{eq3}
\end{equation}
where $F_{mean}$ is the harmonic mean of precision and recall, and $P_{penalty}$ is a fragmentation penalty to account for word order differences.

\paragraph{\textbf{ROUGE}}
ROUGE (Recall-Oriented Understudy for Gisting Evaluation) \citep{lin2004rouge} is a recall-based metric commonly used for summarization but also applicable to translation. The most frequently used variant, ROUGE-N, is defined as equation \ref{eq4}.
\begin{equation}
\text{ROUGE-N} = \frac{\sum_{s \in \text{Ref}} \sum_{n-gram \in s} \text{match}(n-gram)}{\sum_{s \in \text{Ref}} \sum_{n-gram \in s} \text{count}(n-gram)}
\label{eq4}
\end{equation}
where the numerator counts the number of overlapping n-grams between candidate and reference translations, and the denominator is the total count of n-grams in the reference.

%% file: appendix/prompts.tex
In this appendix section, we present all the prompts provided to the LLMs for each step in the dataset creation process.

\subsection{Categorization Prompt}

\begin{tcolorbox}[title=Categorization Prompt, colback=gray!5, colframe=black, fonttitle=\bfseries, coltitle=white, colbacktitle=black]
You are given a query and must decide which of the following categories it falls into:
- attribute identification
- counting
- comparison
- spatial relationships
- logical operations

A single query can have multiple categories. Output only the categories separated by commas, and do not include any extra text or explanations.

Here are some examples:

Q: Are there an equal number of large things and metal spheres?\\
A: comparison, counting, attribute identification

Q: How many objects are either small cylinders or red things?\\
A: logical operations, counting, attribute identification

Q: There is a sphere with the same size as the metal cube; is it made of the same material as the small red sphere?\\
A: attribute identification, comparison

Q: What size is the cylinder that is left of the brown metal thing that is left of the big sphere?\\
A: spatial relationships

Now your query is:

Q: \{\textbf{QUESTION}\}?\\
A:
\end{tcolorbox}

\subsection{Question Generation for ClevrTex}
\begin{tcolorbox}[title=Question Generation for ClevrTex, colback=gray!5, colframe=black, fonttitle=\bfseries, coltitle=white, colbacktitle=black]

You are a helpful assistant specializing in 3D scene understanding.\\
You will receive an image and must generate exactly five question-answer pairs in valid JSON format with the following ten keys:\\
question-1, answer-1, question-2, answer-2, question-3, answer-3, question-4, answer-4, question-5, and answer-5.\\
Each question must be complex by combining at least two of these 3D scene categories: attribute identification (e.g., color, shape, material), counting, comparison (e.g., bigger, smaller, taller), spatial relationships (e.g., left, right, behind), and logical operations (e.g., not, and, or).\\
At least three of the five questions must be WH-questions (e.g., "What," "Which," "Where," "How"), ensuring more WH-questions than yes/no questions. Every question must be answerable with exactly one word (e.g., "yes," "no," "red," "cube").\\
The final response must be strictly the JSON object with the specified ten keys and no additional commentary or formatting.\\

Analyze the following image and create five HARD question-answer pairs as specified.\\
Image : \{\textbf{IMAGE}\}
\end{tcolorbox}

You are a helpful assistant specializing in 3D scene understanding. You will receive an image and must generate exactly five question-answer pairs in valid JSON format with the following ten keys:\\
question-1, answer-1, question-2, answer-2, question-3, answer-3, question-4, answer-4, question-5, and answer-5.\\
Each question must be complex by combining at least two of these 3D scene categories: attribute identification (e.g., color, shape, material), counting, comparison (e.g., bigger, smaller, taller), spatial relationships (e.g., left, right, behind), and logical operations (e.g., not, and, or).

\subsection{Dataset Translation}
\begin{tcolorbox}[title=Dataset Translation, colback=gray!5, colframe=black, fonttitle=\bfseries, coltitle=white, colbacktitle=black]

Translate the following pairs of English questions and answers into Persian accurately. Follow these steps to ensure precision:

1. Understand the Meaning: Read the English question and answer carefully to fully grasp their meaning. Pay attention to context, tone, and any nuances.

2. Identify Key Terms: Recognize important words, technical terms, or idiomatic expressions that may require special handling in Persian.

3. Preserve the Meaning: Ensure the translation conveys the exact same meaning without introducing any ambiguity or unintended changes. Do not perform word-for-word translation if it alters the meaning.

4. Maintain Fluency and Naturalness: The Persian translation should sound natural, fluent, and grammatically correct. Adapt sentence structures as needed to fit Persian language norms.

5. Verify Accuracy: After translating, compare the Persian version with the original English text to confirm that no meaning is lost or altered.

6. Output Format: Each translated question-answer pair must be in a VALID JSON format, with these keys:
en-qa, en-ans, fa-qa, fa-ans

Example:

English Question: What number of other objects are there of the same size as the purple cube?

English Answer: 1

Persian Translation:



Now, translate the following pair of question and answer:

English Question: \{ \textbf{QUESTION} \}
English Answer: \{ \textbf{ANSWER} \}
\end{tcolorbox}

%% file: appendix/resources.tex
\paragraph{No heavy-cluster access.}
We did not have access to institutional HPC clusters. All experiments were executed using commodity GPU notebooks and hosted inference APIs.

\paragraph{Kaggle GPUs (open-source baselines).}
Open-source VLM baselines (e.g., Llama-Vision, InternVL-4B) were run on \emph{Kaggle} notebooks using NVIDIA \textbf{T4} and \textbf{P100} accelerators.
Given VRAM limits, inference used batch size $1$, mixed precision when available, and deterministic decoding.
Where needed, images were resized once and cached; prompts and outputs were written to JSONL logs for exact replay.

\paragraph{Hosted inference (closed + open models).}
For hosted runs we used (i) {HuggingFace Inference} endpoints for open-source checkpoints and (ii) the {AVALAI} API provider for access to proprietary models (e.g., GPT-4o, Gemini-2 Flash).
All API calls used fixed instruction templates, temperature $=0$, and identical decoding limits per language to ensure comparability.
We log request payloads (prompts, seeds, model IDs) and responses (raw text plus parsed answers) with timestamps to enable audit and re-evaluation.

\paragraph{Reproducibility controls.}
(i) Single, versioned prompt templates per language; (ii) deterministic decoding; (iii) seeding of any stochastic pre/post-processing; (iv) per-item caching of model I/O; (v) exact model identifiers and endpoint URIs recorded alongside results.
These controls allow third parties to reproduce our zero-shot evaluations without access to large compute.

\paragraph{Why zero-shot on English (and open-source) only.}
Besides avoiding prompt-engineering confounds, zero-shot evaluation keeps compute and API usage bounded under our resource constraints, while still revealing intrinsic model capability.
Persian ICL experiments are limited to API models to ensure stable formatting and avoid mixing language adaptation with visual reasoning under low-resource hardware.

%% file: appendix/limitations.tex
While PersianClevr marks a meaningful advancement in bilingual 3D visual reasoning benchmarks, particularly for low-resource languages such as Persian, it is not without limitations in its dataset construction and overall scope. The benchmark's dependence on synthetic 3D scenes sourced from CLEVR, Super-CLEVR, and ClevrTex inherently constrains its applicability to real-world settings, as these scenes omit the inherent complexities of natural environments, including variations in lighting, sensor noise, and unstructured backgrounds, which could lead to overly optimistic assessments of model performance in applied domains. Furthermore, with a relatively modest scale of approximately 5k scenes and 10k question-answer pairs, the dataset offers limited coverage of edge cases and may not support comprehensive fine-tuning efforts. Its exclusive emphasis on five core reasoning categories (attribute identification, counting, comparison, spatial relationships, and logical operations) also precludes evaluation of more expansive 3D capabilities, such as semantic segmentation or affordance prediction, while the object repertoire remains confined to geometric primitives and vehicular models, thereby excluding more diverse entities like household objects or natural elements. Additionally, the project's scope was constrained by our available infrastructure and API limits, which restricted the breadth of model evaluations and the generation of larger-scale annotations.